\documentclass[runningheads]{llncs}
\usepackage[T1]{fontenc}
\usepackage{graphicx}

\usepackage{multirow}
\usepackage{amsmath}
\usepackage{amsfonts}

\usepackage{graphicx} % figuras
\usepackage{subcaption}
\usepackage{float}
\usepackage{booktabs}
\usepackage{appendix}
\usepackage{placeins}
\usepackage{hyperref}

\usepackage{mathrsfs}   %para la A de agreement
\usepackage{lmodern}    % para escalar tamaña de letra en acks

\begin{document}
\title{Multi-Dimensional Weighted Agreement}

\author{Jonathan Serrano-Pérez\inst{1,2} \and L. Enrique Sucar\inst{2} \and Carlos del Burgo\inst{3,4}}

\authorrunning{Serrano-Pérez et al.}

\institute{
FCBIyT, Universidad Autónoma de Tlaxcala, Tlaxcala, 
México \and
Instituto Nacional de Astrofísica, Óptica y Electrónica,
Puebla, México \and
Instituto de Astrofísica de Canarias,Tenerife, Spain \and 
Departamento de Astrofísica, Universidad de La Laguna,Tenerife, Spain\\
\email{js.perez@inaoep.mx}, \email{esucar@inaoep.mx},\email{cburgo@ull.edu.es}}

%\institute{Princeton University, Princeton NJ 08544, USA \and
%Springer Heidelberg, Tiergartenstr. 17, 69121 Heidelberg, Germany

%
\maketitle              % typeset the header of the contribution
\begin{abstract}
Crowdsourcing typically consists of sourcing annotations from a pool of non-experts. %However, cases in which humans disagree will be encountered. 
Although effective for large datasets, this approach must deal with inconsistent labeling. Agreement measures quantify the extent to which multiple annotators assign the same labels to the same items and are essential for assessing annotation quality, inter-annotator reliability, validating models against non-expert judgments, and guiding decisions about label consolidation.
In this work, \textit{Multi-Dimensional Weighted Agreement} (MDWA) is proposed to score the agreement of annotators per instance when the labels are arranged in a hierarchy, which enables to either select high confident instances or discard low confident ones. MDWA is able to capture the agreement and disagreement in internal nodes, common situations in hierarchies of tree and directed acyclic graph type respectively. MDWA is compared in two real world datasets against an agreement function focused only in the leaf nodes, showing that MDWA is superior in capturing the agreement of annotators. % in the hierarchy.

\keywords{Agreement function  \and Hierarchical agreement \and Multi-dimensional disagreement \and Learning from disagreement}
\end{abstract}
%
%
%
%\section{Report}

\section{Introduction}
In scientific disciplines such as astrophysics, crowdsourcing harnesses volunteers’ pattern-recognition skills to process large datasets. It can efficiently produce annotations at a fraction of the cost of obtaining them from experts \cite{uma-2021-LFDAS}. However, in almost every large-scale annotation project, cases in which volunteers disagree will be encountered.
In contrast with common supervised learning, when we are learning from crowd annotations, there is uncertainty with respect to the labels of the training data. There could be disagreement between the annotations provided by the crowd for different reasons: (i) Annotator errors; (ii) Interface problems; (iii) Annotation scheme, i.e.,  incomplete, imprecise, etc.; (iv) Ambiguity, i.e, inherent complexity; and (v) Item difficulty, i.e., computer vision: low resolution, natural language processing: different views. There are several approaches to learning from crowd annotations, see \cite{uma-2021-LFDAS}. 
%Disagreement between annotators can be found in several tasks, such as sexism identification \cite{Plaza-2024-EXIST2024,Plaza-2025-EXIST2025}, subjective tasks (for example toxicity classification) \cite{Fleisig-2023-WtMiWMADfST,Mokhberian-2024-CPoCAiSLT}.
An approach is a filtering strategy, where instances with {\em low} agreement are discarded, considering those examples in which there is \textit{high} agreement between the annotators.

Agreement measures quantify the extent to which multiple observers, annotators, or models assign the same labels to the same items and are essential for assessing annotation quality, estimating inter-annotator reliability, validating models against human judgments, and guiding decisions about label consolidation or model deployment \cite{uma-2021-LFDAS}. They capture  consistency, how often labels coincide; high agreement supports trust in labels, while low agreement signals task ambiguity, unclear label definitions, or insufficient annotator training. 

There is a more complex case to measure the agreement, it is when the annotator is asked a series of \textit{structured} questions to label a single instance, that is, all the labels can be arranged in a hierarchy, 
%and thus the annotator follows a path to label the instance. %, the path is a set of labels. %Estimating the agreement of annotators in hierarchies 
so that each annotator classifies an instance with a set of classes, which in turn form a path in the hierarchy. Examples of hierarchies include: hierarchical annotation of utterances \cite{Geertzen-2009-MAAiaCHDAAS,Melamed-2000-TEGHTS}, morphological classification of galaxies, Galaxy Zoo \cite{2008-Lintott-GZ1} and Galaxy Zoo 2 \cite{Hart-2016-GZ2,Willett-2013-GZ2}. Specifically in the last two, images of  galaxies are presented to annotators and they are asked to label them according to their morphology; the same approach applies to their younger siblings\footnote{References to Galaxy Zoo projects can be found at \href{https://data.galaxyzoo.org}{https://data.galaxyzoo.org} }: Galaxy Zoo Hubble, % \cite{Willett-2016-GZHubble}, 
Galaxy Zoo CANDELS, % \cite{Simmons-2016-GZCANDELS}, 
Galaxy Zoo DECaLS, % \cite{Walmsley-2021-GZDECaLS}
and Galaxy Zoo EUCLID.% \cite{euclidcollaboration-2025-GZEUCLID}.    %In most of them, several volunteers are asked to annotate an instance. Nevertheless, some 

Existing measures of agreement \cite{Artstein-2008-ICAfCL} do not work properly for hierarchies, in particular for hierarchies with multiple paths to leaf nodes (represented as directed cyclic graphs), so a new measure of agreement is required for this type of annotations.
This work proposes a statistical framework for quantifying consistency across multiple annotators based on Multi-Dimensional Weighted Agreement (MDWA), a function that is able to score the agreement of annotators per instance when the labels/classes are arranged into a hierarchy. %, in other words, when a series of question were asked to the volunteer, and the answers compose a hierarchy. 
MDWA takes into account the agreement per dimension of the hierarchy, then weights each dimension by the fraction of volunteers that voted in the corresponding dimension, and finally, combines all the local agreements to score the instance. Once all the instances have been scored, low agreement instances can be discarded or high agreement ones can be selected to train a model.
Our MDWA approach is compared against a simple agreement function (which calculates the agreement in  the leaf nodes of the hierarchy) in two real world datasets, Galaxy Zoo 1 (GZ1) \cite{2008-Lintott-GZ1} and Galaxy Zoo 2 (GZ2) \cite{Hart-2016-GZ2,Willett-2013-GZ2}; where it is shown that MDWA is able to capture both the agreement and disagreement in internal nodes of the hierarchy.

The rest of the manuscript is organized as follows. Section \ref{s:RW} presents the related work. Section \ref{s:HMA} introduces hierarchical agreement and the proposed measure. In Section \ref{s:comparison}, MDWA is compared against a simpler agreement function for GZ1 and GZ2. Finally, in Section \ref{s:CFW} conclusions and future work are given.

\section{Related Work} \label{s:RW}

Artstein and Poesio \cite{Artstein-2008-ICAfCL} presented a survey with several agreement functions based on estimating the agreement of two annotators who label the same set of instances given a set of labels. With the annotations of the pair of annotators, a confusion matrix is generated, where the \textit{observed agreement} can be calculated from the diagonal; later, the observed agreement is corrected using the \textit{agreement expected by chance}. The agreement expected by chance can be estimated in different ways, the three best known variants are with $S$ \cite{Bennett-1954-CTLRQ}, $\pi$ \cite{Scott-1955-RoCATCoNS} and $\kappa$ \cite{Cohen-1960-ACoAfNS}. These agreement functions can be extended to multiple annotators by averaging the corrected agreements of each pair of annotators. %However, these function are not able to handle the hierarchy nor are able to score individual instances.
However, in tasks such as GZ1 and GZ2, there are hundreds of thousands of instances, where each annotator was able to label as many instances as it wished, therefore, each annotator labeled a different subset of images, what makes it practically impossible to apply the agreement coefficients $S$, $\pi$, $\kappa$; furthermore, they do not consider that the labels are arranged in a hierarchy. % and we are interested in the agreement per instance.

Melamed and Resnik \cite{Melamed-2000-TEGHTS} is the first work to estimate the agreement of a pair of annotators when the labels are arranged in a hierarchy of tree type. They estimate the agreement of the annotators with the $\kappa$ coefficient by only considering the probabilities in the leaf nodes.  Later, Geertzen and Bunt \cite{Geertzen-2009-MAAiaCHDAAS} extended Cohen's weighted $\kappa$ \cite{Cohen-1968-WeightedKappa} by introducing the metric $\delta$ which acts as the weight. The $\delta$ metric tries to return the distance between the annotations of the two annotators in the hierarchy, nevertheless, it requires two hyper-parameters, $a$ and $b$, whose selection impacts directly the scores of the weighted $\kappa$. However, the selection of the hyper-parameters was not properly studied beyond assigning arbitrary values, making it an unreliable agreement function.

Artstein and Poesio \cite{Artstein-2008-ICAfCL} proposed Eq. \ref{eq:agrori} for computing the observed agreement per instance. Given a set of categories $K$ indexed by $k$, and a set of annotators $C$ indexed by $c$, the observed agreement per instance, $\mathcal{A}$, is given as:
\begin{equation}\label{eq:agrori}
    %\mathscr{cA} c\mathcal{cA} \wedge \land
    \mathcal{A} = \frac{1}{c(c - 1)} \sum_{k=1}^{K } n_{k} (n_{k} - 1)
\end{equation}
where $n_{k}$ is the number of times the instance is classified as category $k$. If we do not have information regarding the number of annotators for each category, we can approximate Equation \ref{eq:agrori} in terms of the probabilities (estimated from the fraction of annotators that selected the class), with Equation \ref{eq:agree}:
%A classical probability-based agreement formula is

\begin{equation}
    \mathcal{A}=\sum _{k \in K}P(k)^{2} \label{eq:agree}
\end{equation}
where  $P(k)$ is the probability according to the percentage of annotators that classified the instance with the $k$-th class. This function is the inverse of the {\em entropy}, so a higher agreement implies a lower entropy. %The agreement for two classes against the probability of one class (the other is simply the complement to one) is illustrated in Figure \ref{agr-prob}. 
Moreover, the minimum value that the agreement can take is $1/|K|$, where $|K|$ is the cardinality of $K$, and this value can be used as the agreement expected by chance \cite{Artstein-2008-ICAfCL}.
This agreement function is designed for single categorical labels and is not well adapted to modern annotation settings that are multidimensional or hierarchical. 

%On the other hand, Kamar et al. \cite{Kamar-2015-PfCHT} introduced the concept of \textit{hierarchical consensus} that expands consensus tasks (which in turn centers on identifying a single correct answer based on pieces of evidence collected from a population of workers \cite{Kamar-2012-CHaMIiLSC}) by seeking increasingly more detailed answers by hiring more \textit{workers}. Hierarchical consensus is applied to different task such as multi-agent cooperation tasks \cite{Feng-2024-HCBMARL,Hou-2019-HCPvGIE}, learning from multi-view data \cite{Bai-2024-AHCLMfDMVDC,Xia-2025-HCNfMFL} and crash-recovery failures \cite{Golab-2020-TRCH}. Nevertheless, any of them is focused in scoring instances in order to rank them by the agreement of annotators. \\

Real-world problems can involve multiple label dimensions arranged in either tree or directed  acyclic graph (DAG) structured label spaces where partial agreement at internal nodes matters. For these cases, adapted agreement metrics that account for partial agreements across dimensions and penalize path-level disagreement are required. %yield more informative and task-relevant assessments than unidimensional statistics.

\section{Hierarchical and Multi-Dimensional Agreement} \label{s:HMA}
%First of all, in multi-dimensional classification \cite{Sucar-2021-book2nd} an instance $x \in \mathbb{R}^{m}$, described by $m$ atributes, is associated to a vector $y=[c_{1}, ...,c_D]$, that is, it is associated to a class in each of the $D$ dimensions. 
%In multidimensional classification, each dimension is defined from the beginning. However, in hierarchical classification, it is not the case and they must be properly defined. 

The hierarchy, $H$, can be denoted with graph notation: $H = (L, E)$, where $L$ is the set of nodes (classes/labels) and $E$ is the set of edges that links the nodes. In this paper, the $i$-th dimension in the hierarchy is defined as \textit{the set of nodes, $L_i$, which share the same set of parent nodes}, that is:
\begin{equation}
    \forall a,b \in L_i: \mathrm{Parents}(a)=\mathrm{Parents}(b). \label{eq:same_parents}
\end{equation}
Additionally, equation \ref{eq:const_dim} is a constraint that avoids splitting a dimension into several minor dimensions:
%\begin{equation}
%        \forall a \in A_i, \forall b \in A_j, i\neq j: Parents(a)\neq Parents(b), \label{eq:const_dim}
%\end{equation}
\begin{equation}
        \forall i,j \in \{1,2,...,D\}, i\neq j; a \in L_i, b \in L_j : \mathrm{Parents}(a)\neq \mathrm{Parents}(b), \label{eq:const_dim}
\end{equation}
where $D$ is the number of dimensions in the hierarchy. Furthermore, the union of all the dimensions must be equal to the set of nodes of the hierarchy, and the intersection of each pair of dimensions must be the empty set:
\begin{eqnarray}
    \bigcup_{i=1}^{D}L_{i} = L, \\
    L_i\cap L_j=\emptyset, \;\;\;\;\;\;   i\neq j . \label{eq:const_intersection}
\end{eqnarray}
%that is, the dimensions of the hierarchy must be collectively exhaustive and mutually exclusive.
Therefore, if a hierarchy can not be decomposed into dimensions, i.e. it does not comply equations \ref{eq:same_parents} to \ref{eq:const_intersection}, the proposed agreement function can not be applied. All hierarchies of tree type can be decomposed into dimensions. %however, only a minor amount DAG hierarchies carefully designed comply them.
On the other hand, only carefully designed hierarchies of DAG type can be decomposed. For instance, GZ2 was designed as a set of questions whose answers (labels) form a hierarchy of DAG type, see \cite{Hart-2016-GZ2,Willett-2013-GZ2}. 
%Appendix \ref{s:tips} gives some example of how the hierarchies can be generated from a set of questions. \\

Section \ref{s:wha} presents a first attempt to capture the hierarchical agreement. In section \ref{s:mdwa} the proposed method for hierarchical agreement is introduced.

\subsection{Weighted Hierarchical Agreement} \label{s:wha}

Initially, the Weighted Hierarchical Agreement (WHA) function was proposed to extend agreement to hierarchical label spaces, which follows the main idea of Melamed and Resnik \cite{Melamed-2000-TEGHTS} on focusing only in the leaf nodes, while is extended to hierarchies of DAG type. %However, WHA focuses exclusively on leaf-level agreement and therefore overlooks discrepancies at internal nodes:
WHA requires the fraction of annotators that arrive to each leaf node. From equation \ref{eq:agree}, the corrected agreement per instance is applied to the leaf nodes as shown in equation \ref{eq:wha}:
\begin{equation}
    %\mathrm{WHA} = \sum_{k\in\mathrm{Leaves}} P(k)^{2} \label{eq:wha}
     \mathrm{WHA} = \frac{\left ( \sum_{k\in\mathrm{Leaves}} P(k)^{2}  \right )-\frac{1}{\left | \mathrm{Leaves}\right |}}{1-\frac{1}{\left | \mathrm{Leaves}\right |}}     \label{eq:wha}
\end{equation}
where \(\mathrm{Leaves}\) is the set of leaf nodes in the hierarchy with $|\mathrm{Leaves}| \geq2$, and \(P(k)\) is the fraction of volunteers that classify the instance in class \(k\). Then, the sum of the fraction of volunteers  at the leaf nodes is equal to 1: $\sum_{k\in\mathrm{Leaves}} P(k)  = 1.$

However, if the probabilities per dimension are known, i.e:
\begin{equation}
    \forall i \in \{1,...,D\}: \sum _{k\in L_i} P_i(k) = 1, \label{eq:mdwa_condition}
\end{equation}
the fraction of annotators in each node, \(P(k)\), can be estimated recursively as:
\begin{equation}
    P(k) =
    \begin{cases}
        P_1(k), & \text{if the parent of \(k\) is the root node (1st dim.)},\\%[2pt]
        P_*(k) \cdot \displaystyle\sum_{y\in \mathrm{Parents}(k)} P(y), & \text{otherwise},
    \end{cases}
    \label{eq:probx}
\end{equation}
where \(P_*(k)\) denotes the probability of node \(k\) in its corresponding dimension. %, and the \textit{root} node does not count as parent.

For completeness, an equivalent path-based formulation of WHA for a single instance is shown in equation \ref{eq:wha_path_based}:
\begin{equation}
    %\mathrm{WHA} = \sum_{k\in\mathrm{Leaves}}
    %\left[
    %    P_*(k)\left(\sum_{t\in T_k}\prod_{s\in S_t} P_*(s)\right)
    %\right]^2, 
    \mathrm{WHA} = \frac{\left ( \sum_{k\in\mathrm{Leaves}}
    \left[
        P_*(k)\left(\sum_{t\in T_k}\prod_{s\in S_t} P_*(s)\right)
    \right]^2  \right )-\frac{1}{\left | \mathrm{Leaves}\right |}}{1-\frac{1}{\left | \mathrm{Leaves}\right |}}
    \label{eq:wha_path_based}
\end{equation}
where \(T_k\) is the set of paths from the root node to the leaf \(k\), and \(S_t\) is the set of nodes on path \(t\) without including node $k$. 

In short, WHA corresponds to the agreement per instance computed over leaf nodes, that is, WHA does not account for agreement at internal nodes. % beyond using the probabilities of internal nodes to compute the probabilities of the leaf nodes.

\subsection{Multi-Dimensional Weighted Agreement} \label{s:mdwa}
Another way of estimating the agreement per instance is in a multidimensional scenario, i.e. there are several dimensions (questions, problems) and each one has its own set of classes; in this way the \textit{observed Multi-Dimensional Weighted Agreement} (oMDWA) is proposed as follows:
%\begin{equation}
%    MDWA= \frac{1}{\sum_{i=1}^{D} w_{i} } \cdot \sum_{i=1}^{D}(w_{i} \cdot Agr_{i})
%\end{equation}
\begin{equation}
    \mathrm{oMDWA}= \frac{\sum_{i=1}^{D}(w_{i} \cdot \mathcal{A}_{i})}{\sum_{i=1}^{D} w_{i} } 
\end{equation}
where $D$ is the number of dimensions, $\mathcal{A}_{i}$ is the observed agreement per instance for the $i$-th dimension and $w_{i}$ is its weight (the number or fraction of annotators in the $i$-th dimension):
\begin{equation}
    w_{i}=\sum_{k \in L_{i}}P(k) .   \label{eq:weights}
\end{equation}
That is, oMDWA is a combination of the observed agreements of the different dimensions, which are weighted by the amount of annotators.

%Considering that each dimension may have different number of classes

However, considering that each dimension may have a different number of classes, the agreements may be biased toward dimensions with few number of classes \cite{Artstein-2008-ICAfCL}.  %For instance, supposed 2 dimensions, the first has 2 classes while the second has 5, the weights are $w_{1}=w_{2}=1$ and there is perfect disagreement in both dimensions, that is, $Agr_{1}=0.5$ and $Agr_{2}=0.2$, therefore,  $MDWAnS=0.35$  is the agreement score. %; that is, the dimension 1 contributes more than the second, even though, in both cases there is perfect disagreement.
%This example highlights how dimensions with fewer classes may disproportionately influence the overall agreement score, even when disagreement is equally strong across dimensions. This motivates the need for  normalization strategies in multi-dimensional evaluation, in other words, a correction of the observed agreement \cite{Artstein-2008-ICAfCL}.
Therefore, the agreement per instance of the $i$-th dimension is corrected as shown in equation  \ref{eq:ScAgr}:
\begin{equation}
    \mathcal{CA}_{i} = \frac{\mathcal{A}_{i}-\frac{1}{|L_{i}|}} {1-\frac{1}{|L_{i}|} }. \label{eq:ScAgr}
\end{equation}
%where $Agr_{i}$ is the classical agreement for the $i$-th dimension, and $|A_{i}|$ is the cardinality of $A_i$.
Therefore, MDWA is defined in equation \ref{eq:mdwa}:
\begin{equation}
    \mathrm{MDWA}= \frac{\sum_{i=1}^{D}(w_{i} \cdot \mathcal{CA}_{i})}{\sum_{i=1}^{D} w_{i} }. \label{eq:mdwa}
\end{equation}
In this way, the range of MDWA is in $[0,1]$, where 1 means perfect agreement and 0 perfect disagreement. MDWA requires to know the probabilities per dimension, $P_*(k)$, to estimate the agreements per dimension.
%\begin{equation}
%    \forall i \in \{1,...,D\}:\sum_{k \in K_{i}}P_i(k)=1    \label{eq:mdwa_condition}
%\end{equation}

%Finally, following the previous example, $ScAgr_{1}=0$ and $ScAgr_{2}=0$, therefore, $MDWA$ is equal to zero, which is consistent with both dimension.

\subsection{Examples} \label{s:examples}
Examples in this section show how MDWA is calculated, and how WHA ignores the agreement in internal nodes while MDWA does not.

\begin{figure}[t]
	\centering

    \begin{subfigure}{0.49\columnwidth}
        \centering
        \includegraphics[width=0.35\columnwidth]{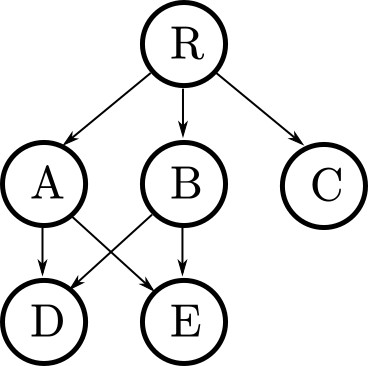}
        \caption{}
        \label{f:hier-ex}
    \end{subfigure}           
    \begin{subfigure}{0.49\columnwidth}
        \centering
        \includegraphics[width=0.5\columnwidth]{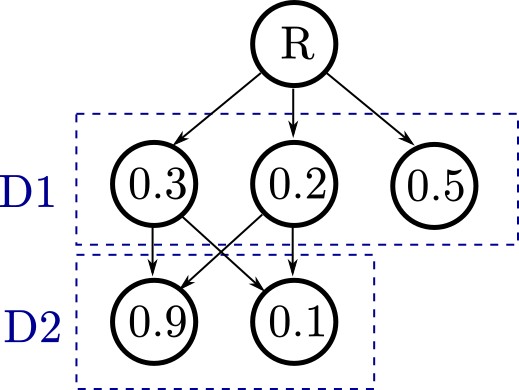}
        \caption{}
        \label{f:ex-mdwa-pkd}
    \end{subfigure}       
    
    \begin{subfigure}{0.49\columnwidth}
    \centering
        \includegraphics[width=0.6\columnwidth]{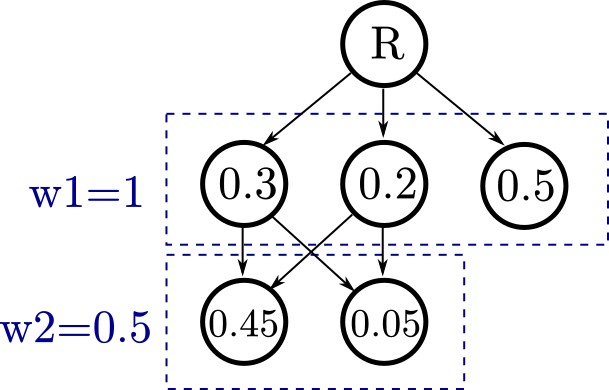}
        \caption{}
        \label{f:ex-mdwa-pk}
    \end{subfigure} 
    \begin{subfigure}{0.4\columnwidth}
    \centering
        \includegraphics[width=0.6\columnwidth]{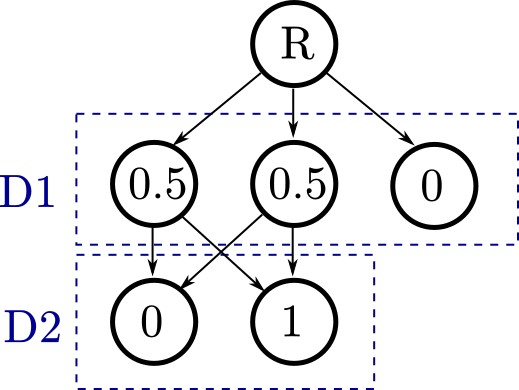}
        \caption{}
        \label{f:ex-mdwa-d}
    \end{subfigure} 
    
    \caption{(a) Hierarchy of DAG type which can be decomposed into two dimension: $\{A,B,C\}$ and $\{D,E\}$. Subfigures (b) and (c) are for example 1 while subfigure (d) is for example 2. (b) Each box represents a dimension, D1 and D2; and each node shows the fraction of annotators per dimension, $P_*(k)$. (c) It shows the fraction of annotators per class, $P(k)$, estimated with equation \ref{eq:probx}; as well as the weight of each dimension by adding the probabilities $P(k)$ in each one. (d) Each class shows the fraction of annotators, $P_*(k)$, in the corresponding dimension. In this case, $P(k)$ is equal to $P_*(k)$, and the weights are $w_{1}=w_{2}=1$.  }
  \label{f:hier-examples}
\end{figure}

Fig. \ref{f:hier-ex} shows the hierarchy for the examples, which is a DAG formed by 5 nodes in two dimensions, the first composed of 3 nodes while the second of two. \\

\noindent \textit{Example 1}. Fig. \ref{f:ex-mdwa-pkd} shows the fraction of annotators per dimension that classified an instance at each class , i.e $P_*(k)$. Which is the agreement, MDWA and WHA?

First, $P_*(k)$, provided in Fig. \ref{f:ex-mdwa-pkd}, complies equation \ref{eq:mdwa_condition}, because the sum of the probabilities at each dimension adds up to one. Then, $P(k)$ are estimated recursively with equation \ref{eq:probx} as shown in Fig. \ref{f:ex-mdwa-pk}, the weights of each dimension are obtained by adding the probabilities $P(k)$ in each dimension. With all the required elements, the corrected agreements can be calculated: $\mathcal{CA}_1=0.07$ and $\mathcal{CA}_2=0.64$. Therefore, the agreement score of MDWA is 0.26.

WHA is calculated with equation \ref{eq:wha} using the probabilities $P(k)$ of each leaf node, resulting in 0.1825. %0.455.
In this example, MDWA produces a higher value than WHA, suggesting that there is higher agreement than the indicated by WHA.

\textit{Example 2.} Fig. \ref{f:ex-mdwa-d} shows the fraction of annotators that classified an instance in each class per dimension. Which are the agreements, WHA and MDWA? %, what happens if the probabilities of A and B change in Fig. \ref{f:ex-mdwa-d}, for instance $P(A)=0.9$ and $P(B)=0.1$?, what if $P(A)=1$ and $P(B)=0$?
The scores of both agreement functions are: MDWA=0.65, and WHA=1.

%$ScAgr_{1}=0.25$ and $ScAgr_{2}=1$, so $MDWA=0.65$. On the other hand, WHA applied to the leaf nodes ($P'(k)$) is equal to 1.

As it can be seen in the second example, because WHA is focused only on the leaves nodes, it is unable to detect disagreement in upper levels, providing an overestimated score. On the other hand, MDWA is able to detect the disagreement in each dimension which is reflected in the final score.

\section{Comparison of WHA and MDWA} \label{s:comparison}
%In this section, WHA and MDWA are compared in two real case scenarios. %The first, Galaxy Zoo 1 \cite{2008-Lintott-GZ1} where the classes can be arranged in a hierarchy of tree type. And the second is Galaxy Zoo 2 \cite{Hart-2016-GZ2,Willett-2013-GZ2}, where the classes are arranged in hierarchy of DAG type. In both cases, the volunteers were asked to label several images, so each image was labeled by several volunteers. % following an structured series of questions.

\subsection{MDWA vs WHA in Galaxy Zoo 1}
\begin{figure}[b!]
	\centering
    
    %\begin{subfigure}{0.5\columnwidth}
        \includegraphics[width=0.45\columnwidth]{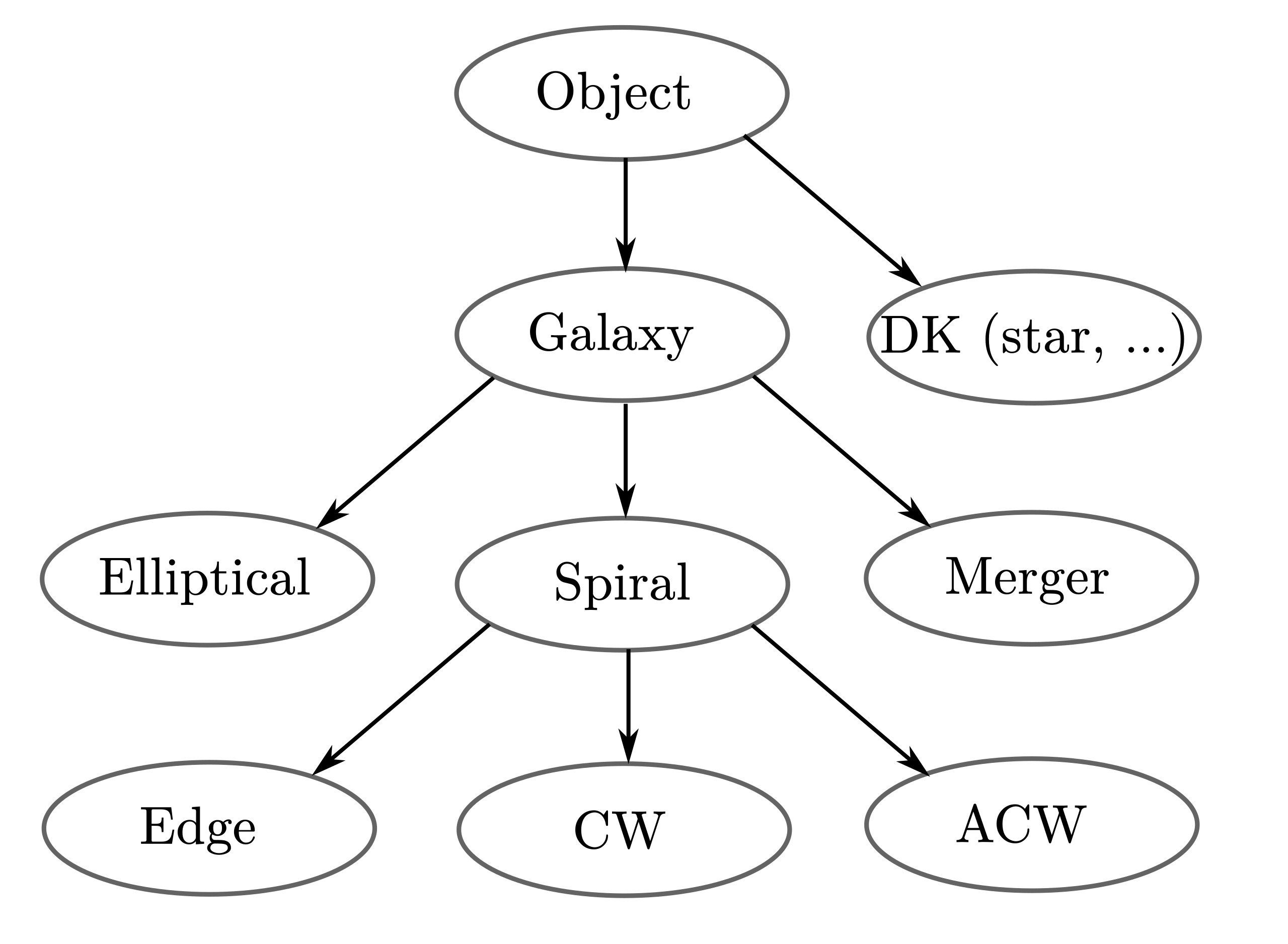}
        %\caption{Density distributions}
        %\label{f:nt_em}
    %\end{subfigure}       
    
    \caption{Hierarchy of GZ1. In Lintott et al. \cite{2008-Lintott-GZ1}, they focused the annotation of volunteers in the leaf nodes, the classes \textit{Galaxy} and \textit{Spiral} are implicit. }
  \label{f:hierarchy_gz1}
\end{figure}

%Both MDWA and WHA are able to work in hierarchies of tree type. 
In this section, both functions are compared in the case of GZ1 \cite{2008-Lintott-GZ1} ($\sim$660,000 instances), where the classes are arranged in a hierarchy of tree type, as shown in Fig. \ref{f:hierarchy_gz1}.

\subsubsection{Data distribution:}
\begin{figure}[tb]
	\centering
    
    \begin{subfigure}{0.49\columnwidth}
        \includegraphics[width=0.95\columnwidth]{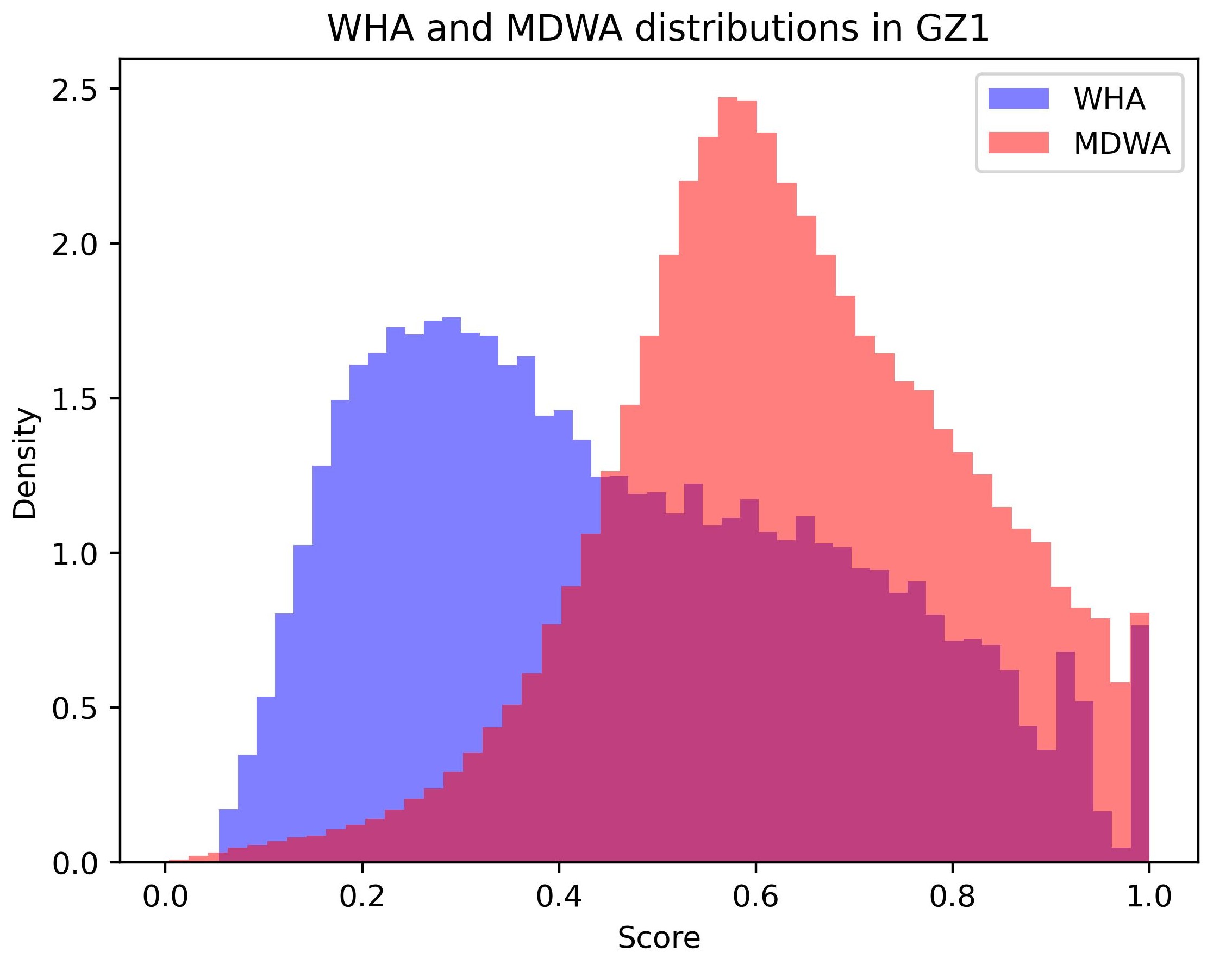}
        %\caption{Density distributions}
        \caption{}
        \label{f:dist_wha_mdwa_gz1}
    \end{subfigure}       
    % sample of 
    %\begin{subfigure}{0.49\columnwidth}
    %    \includegraphics[width=0.75\columnwidth]{images/scatter_whacorrected_mdwa_1000p_gz1.jpeg}
    %    \caption{}
    %    %\caption{Density distributions}
    %    \label{f:scatter_wha_mdwa_gz1}
    %\end{subfigure}       
    \begin{subfigure}{0.49\columnwidth}
        \includegraphics[width=0.92\columnwidth]{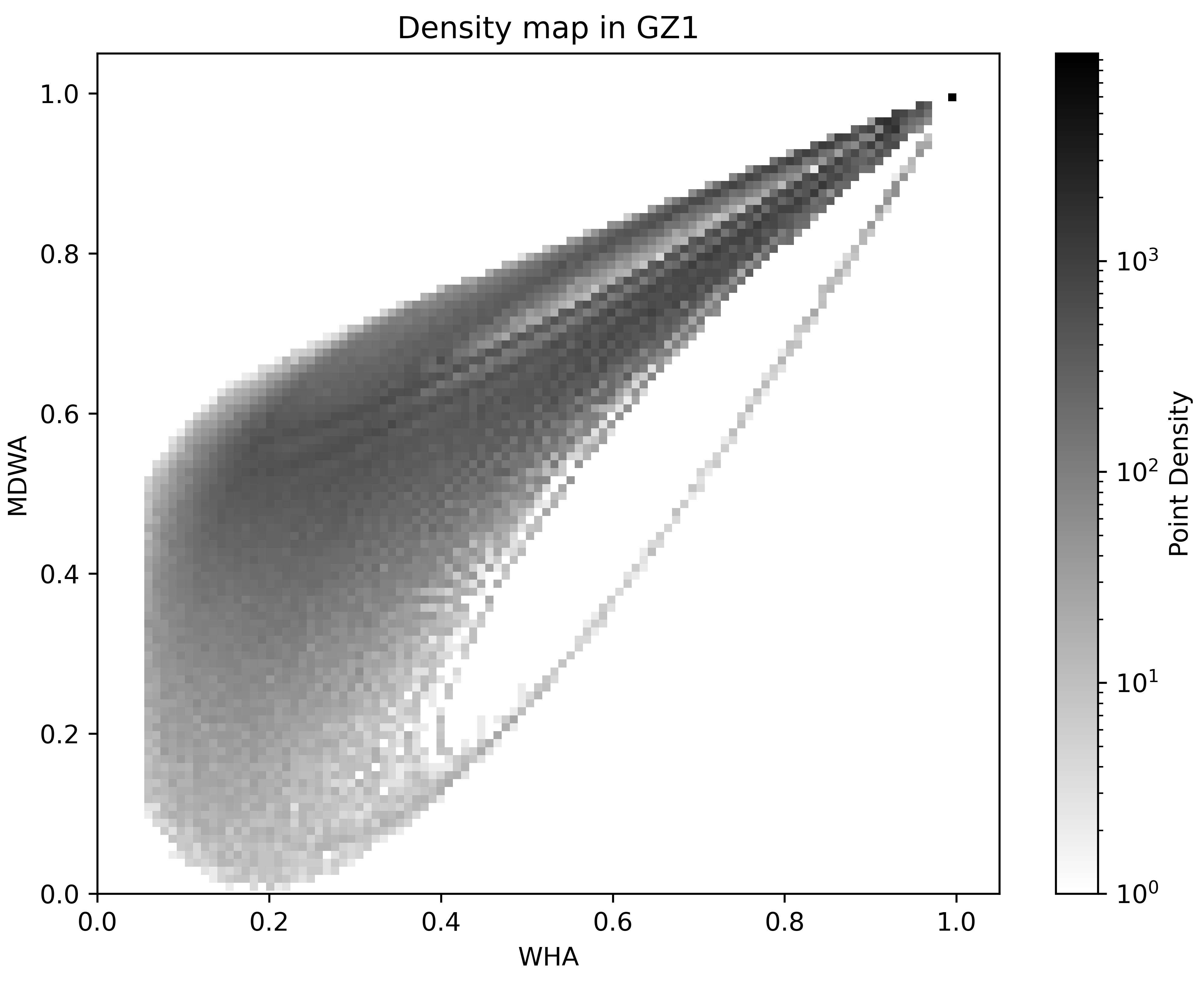}
        \caption{}
        %\caption{Density distributions}
        \label{f:mapdensity_wha_mdwa_gz1}
    \end{subfigure}

    \caption{(a) Distribution of the scores of WHA and MDWA in GZ1. (b) Density map of WHA and MDWA in GZ1. (Best seen in color.) }%, darker areas contain a higher concentration of points than whiter ones. (Best seen in color.)}
  
\end{figure}

Figure \ref{f:dist_wha_mdwa_gz1} illustrates the distributions of WHA and MDWA. It can be seen, the mode of MDWA is greater than the one of WHA, and in general, the distribution of MDWA produces greater scores. %In this case, neither of them appears to have a normal distribution.
While both metrics yield identical counts for perfect agreement (9636 instances with score equal to one), MDWA consistently assigns higher values than WHA in the intermediate agreement ranges, particularly between (1, 0.5]. This because MDWA considers the agreement in internal nodes, which amplifies the scores of instances. %This trend suggests that MDWA places greater emphasis on moderate agreements, amplifying their contribution relative to WHA. Conversely, in lower agreement intervals such as (0.5, 0.3], MDWA values drop sharply, indicating a more selective weighting scheme.

Figure \ref{f:mapdensity_wha_mdwa_gz1} presents the density map of the scores produced by WHA and MDWA in GZ1. It allows for a preliminary assessment of their correlation and distribution across the sample.

\subsubsection{Pearson correlation and statistical tests:}
The Pearson correlation coefficient %\cite{Pearon} 
is used to estimate the linear correlation between two random variables.
It was found to be 0.878 between MDWA and WHA, indicating a strong positive linear relationship between the two functions. This high correlation suggests that, despite their different weighting schemes, both measures tend to rank agreement levels similarly across the dataset.

The Kolmogorov--Smirnov test (KS) \cite{KolmogorovSmirnov-1933-SDEdULdD,Smirnov-1948-TfEtGoFoED} for two samples is a nonparametric method used to compare the empirical distribution functions of two variables. It evaluates the maximum difference between their cumulative distributions to determine whether they come from the same underlying population.
It yielded a statistic of 0.393 and a p-value of 0.0  when applied to WHA and MDWA, indicating a statistically significant difference between the two distributions. %This result suggests that WHA and MDWA do not follow the same distribution. %#, reinforcing the observation that their weighting schemes produce distinct agreement profiles.

%\FloatBarrier
\subsection{MDWA vs WHA in GZ2}
\begin{figure}[htb]
	\centering
    
    %\begin{subfigure}{0.5\columnwidth}
        \includegraphics[width=0.8\columnwidth]{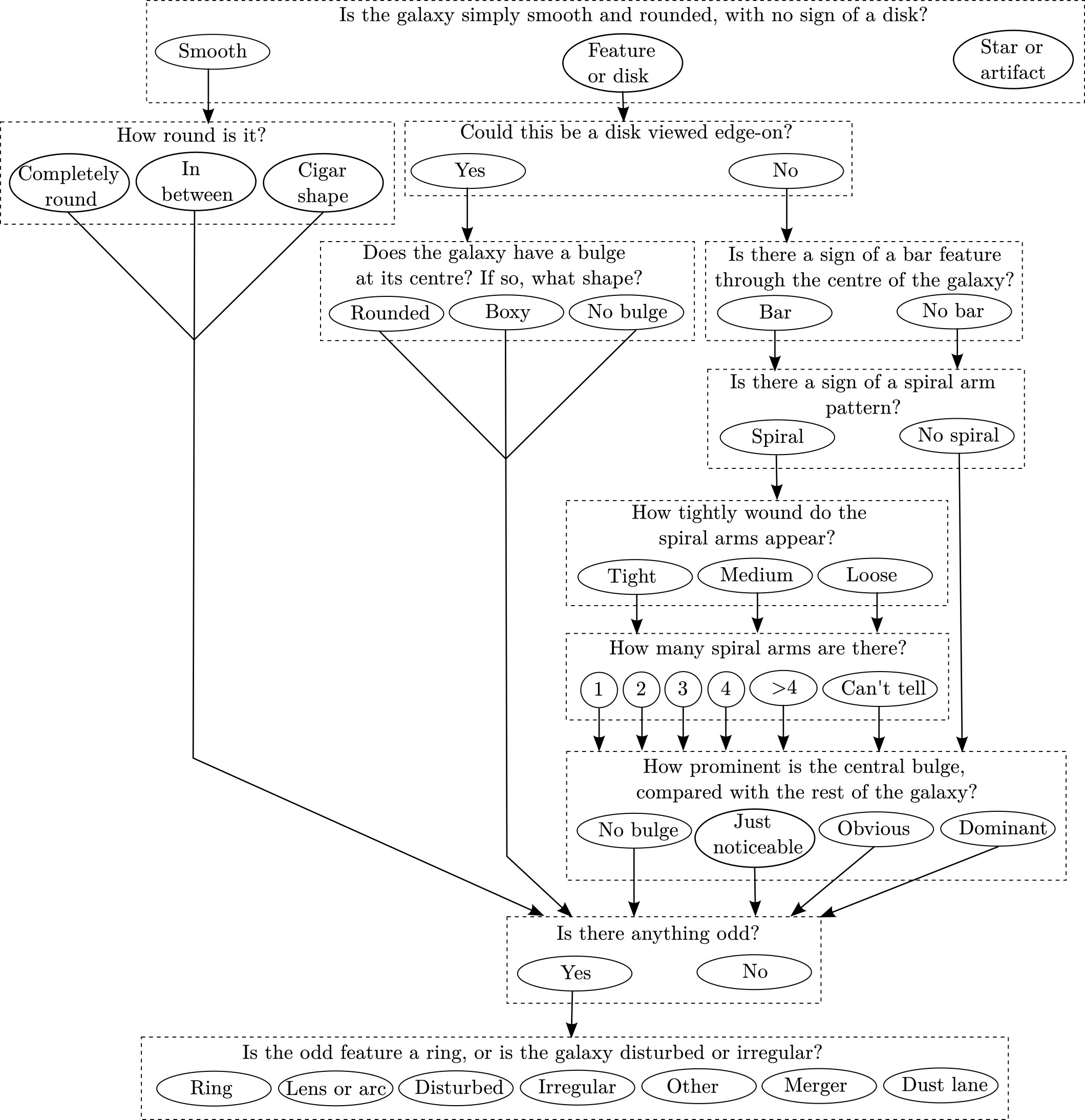}
        %\caption{Density distributions}
        %\label{f:nt_em}
    %\end{subfigure}       
    
    \caption{Hierarchy of GZ2 \cite{Hart-2016-GZ2,Willett-2013-GZ2}. A series of structured questions were asked to volunteers to label the images. The boxes contain the questions and the answers. % The ellipses are the available labels and each box contains the answers/labels of a question (dimension). 
    }%If the selected label by the volunteer points to another question, then the classification of the image continues, else, it has finished. }
  \label{f:hierarchy_gz2}
\end{figure}

This section presents a comparison of the agreement measures, WHA and MDWA, in the case of GZ2 \cite{Willett-2013-GZ2} ($\sim$300,000 instances). GZ2 is a more complex scenario with 37 classes in a DAG hierarchy, as shown in Fig. \ref{f:hierarchy_gz2}.  %The distribution of the data can be found in section \ref{s:dd} and, the Pearson correlation and Kolmogorov-Smirnov test are shown in section \ref{s:pearson-and-ttest}. % and a summary in section \ref{s:comparison-summary}.

\subsubsection{Data Distribution:} \label{s:dd}
\begin{figure}[htb]
	\centering
    
    \begin{subfigure}{0.49\columnwidth}
        \includegraphics[width=0.95\columnwidth]{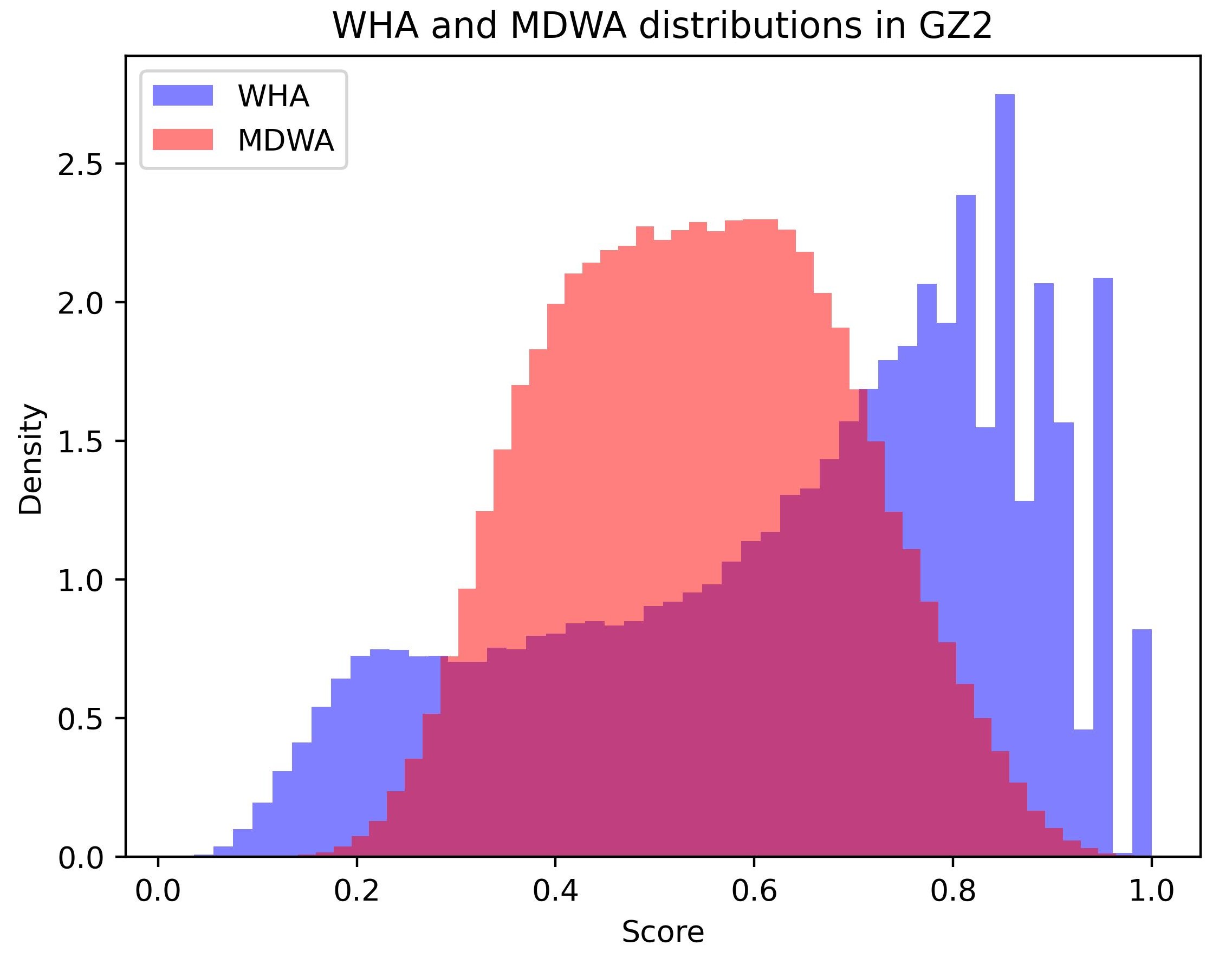}
        \caption{}
        %\caption{Density distributions}
        \label{f:dist_wha_mdwa_gz2}
    \end{subfigure}       
    %\begin{subfigure}{0.49\columnwidth}
    %    \includegraphics[width=0.8\columnwidth]{images/scatter_whacorrected_mdwa_1000p_gz2.jpeg}
    %    \caption{}
    %    %\caption{Density distributions}
    %    \label{f:scatter_wha_mdwa_gz2}
    %\end{subfigure}       
    \begin{subfigure}{0.49\columnwidth}
        \includegraphics[width=0.93\columnwidth]{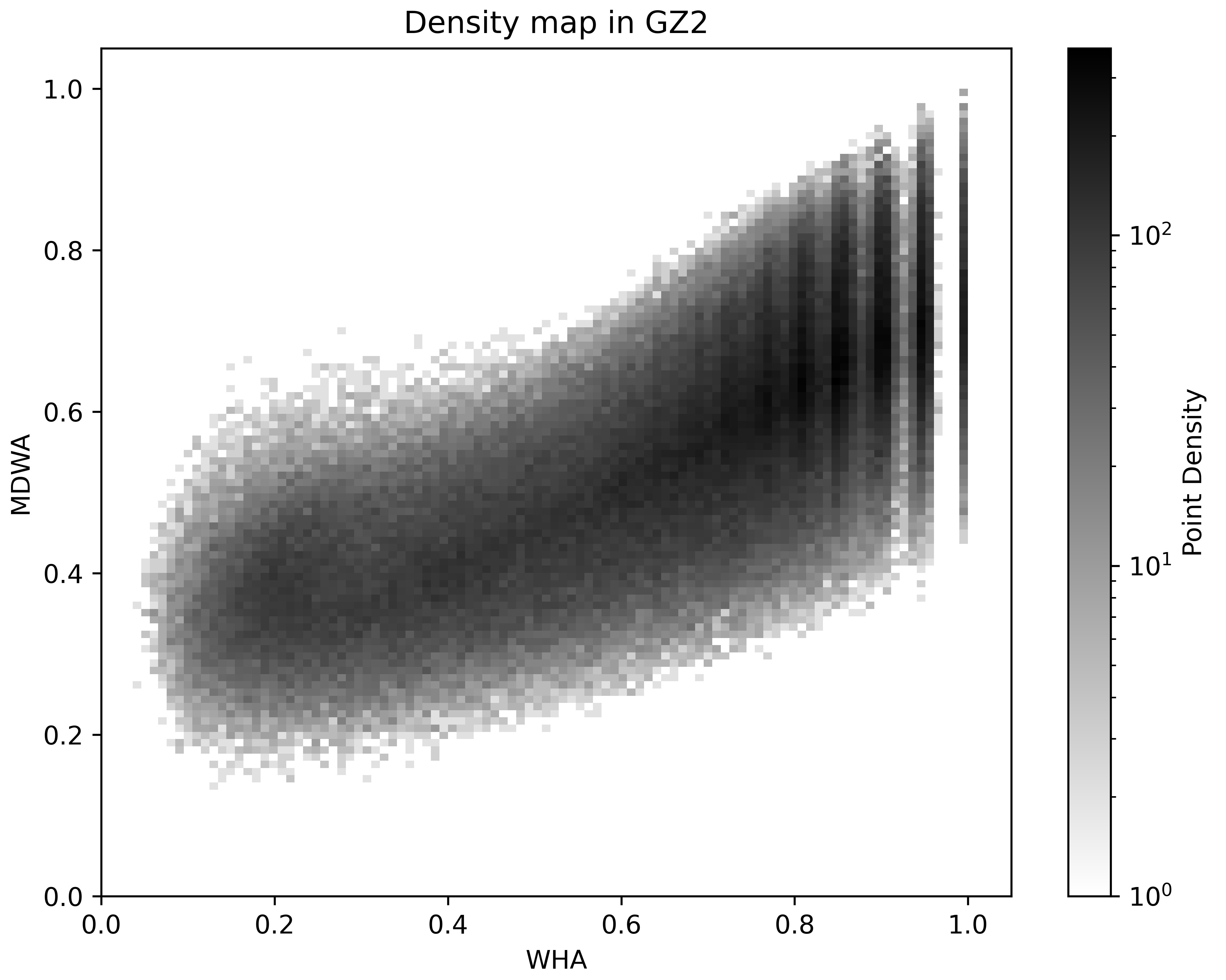}
        \caption{}
        %\caption{Density distributions}
        \label{f:mapDensity_wha_mdwa_gz2}
    \end{subfigure}       
    
    %\caption{}

    \caption{(a) Distribution of the scores of WHA and MDWA in GZ2. (b) Density map of WHA and MDWA in GZ2. }%, darker areas contain a higher concentration of points than whiter ones.}
  
\end{figure}
Figure \ref{f:dist_wha_mdwa_gz2} illustrates the distributions of WHA and MDWA. Notably, MDWA appears to follow a bell-shaped curve consistent with a normal distribution, suggesting a balanced spread around its mean. In contrast, WHA exhibits left skewness, with most values concentrated toward the right and a tail extending to the left.
%WHA shows a left-skewed behavior, indicating a concentration of values toward the rights lower end.

In this case, while WHA reports a substantial number of instances with high agreement—particularly 4,900 with perfect agreement and over 90,000 above 0.8—MDWA reveals a markedly different pattern. Only 8 instances reach perfect agreement, and fewer than 12,000 fall above the 0.8 threshold. This stark contrast indicates that MDWA captures a more nuanced and stringent view of agreement, suggesting that the underlying classification problem is considerably more challenging than initially portrayed by WHA.

A manual review was conducted on the eight cases where MDWA assigned a perfect agreement score of 1, confirming that annotators were indeed in full agreement across all relevant nodes. In contrast, additional examples where WHA reported an agreement of 1 revealed a different scenario: although a leaf node had a probability of one, the internal nodes showed different probabilities. This indicates that annotators reached the same leaf node through different hierarchical paths, underscoring WHA’s limitation in capturing structural disagreement.

\begin{figure}[t!]
	\centering

    \begin{subfigure}{0.32\columnwidth}
        \centering
        \includegraphics[width=0.8\columnwidth]{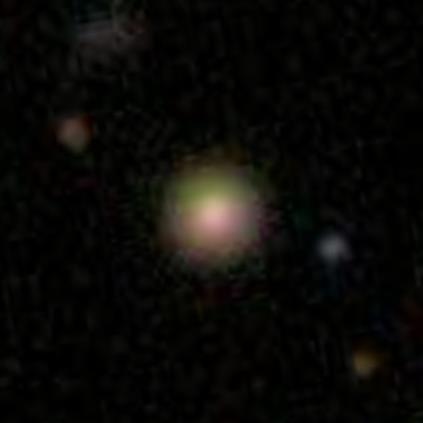}        
    \end{subfigure}      
    %\begin{subfigure}{0.32\columnwidth}
    %    \centering
    %    \includegraphics[width=0.8\columnwidth]{images/examples_MDWA/0.8_587725083038515542.jpeg}        
    %\end{subfigure}  
    \begin{subfigure}{0.32\columnwidth}
        \centering
        \includegraphics[width=0.8\columnwidth]{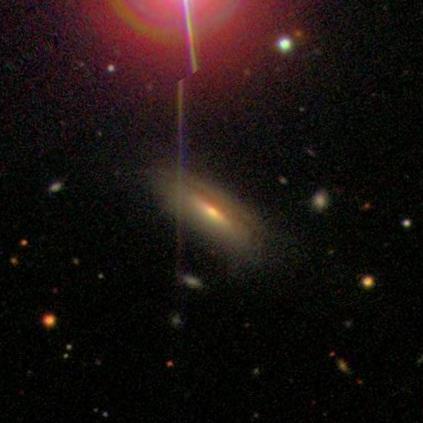}        
    \end{subfigure}

    \caption{Examples of galaxy images from GZ2 with different levels of agreement. Left: A case with MDWA=1, it was classified as smooth, completely round without anything odd. 
    %(center) MDWA$\approx$0.8, it was \textit{mostly} labeled as a galaxy smooth, in-between without anything odd. % (few, features or disk, no edge on, no bar, no spiral, no bulge, with something odd as other). 
    Right:  MDWA$\approx$0.2, there is high disagreement among volunteers, just in the first question most volunteers selected either smooth or features-or-disk, from the first the votes are split into in-between and cigar-shape; from features-or-disk, votes are split in half between yes and no edge-on, etc.}
  \label{f:examples_gz2_mdwa}
\end{figure}

Fig. \ref{f:mapDensity_wha_mdwa_gz2} presents  the density map of the scores produced by WHA and MDWA in GZ2. 
As it can be seen, several vertical lines appear on the right side of the figure. This behavior is driven by the WHA metric, which disregards agreement across internal nodes or dimensions, leading to repeated values that cluster along fixed positions on the horizontal axis\footnote{This behavior can be easily shown extending example 2 by varying the probabilities per dimension of nodes A and B, for example with $P_1(A)=0.9$ and $P_1(B)=0.1$, MDWA is equal to 0.865 while WHA is again 1.  }. Finally, Fig.\ref{f:examples_gz2_mdwa} presents some examples of images with different levels of agreement produced by MDWA.

 %This behavior of WHA was previously demonstrated in Example 2 of Section \ref{s:examples}, where the measure yielded identical values despite differences in the internal node assignments. The outcome remained unchanged because WHA only considers agreement at the leaf nodes, ignoring variations in the internal structure. %This highlights a limitation of WHA when capturing hierarchical nuances in the data.

\subsubsection{Pearson correlation and statistical test} \label{s:pearson-and-ttest}
The Pearson correlation coefficient was applied to WHA and MDWA to assess their linear relationship. The resulting coefficient was 0.752, indicating a  positive correlation. %When computed over the sample of 1,000 points, the correlation remained consistent, yielding a value of 0.754. %This suggests that the association between WHA and MDWA is stable across different subsets of the data.
The KS test yielded a statistic of 0.328 and a p-value of 0.0 when applied to WHA and MDWA, indicating a statistically significant difference between the two distributions. This result suggests that WHA and MDWA do not follow the same distribution.

%The Student's t-test was applied to compare WHA and MDWA. Using the full set of instances, the test yielded a t-statistic of 285.483 with a p-value of 0.0, while the sample of 1,000 points produced a t-statistic of 12.099, also with a p-value of 0.0. In both cases, the results are statistically significant at the $\alpha = 0.05$ level, indicating a strong rejection of the null hypothesis and confirming that the differences between WHA and MDWA are unlikely to be due to random variation.

%Pearson (all galaxies): 0.752 %(p-value = 0).
%Pearson (1000 galaxies): 0.754 %(p-value = 0).

%t-studen:
%t (all galaxies): 285.483 (p-value = 0.0) % t(WHA,MDWA)
%t (1000 galaxies): 12.099 (p-value = 0.0)   % t(WHA,MDWA)
%with $\alpha=0.05$, bothe agreement are significantly different. 

%\subsection{Summary}\label{s:comparison-summary}

\subsection{Discussion}
One notable observation is that MDWA tend to yield higher scores than WHA in GZ1, while it produced lower scores than WHA in GZ2. Why does this behavior occur?

First, we must take into account that both tasks have an inherent difficulty, being GZ2 much harder than GZ1 by the following points: \textit{Number of classes:} GZ1 contains only 8 classes, whereas GZ2 has 37. \textit{Hierarchical structure:} in GZ1, the classes are organized in a tree-like hierarchy, while in GZ2 they follow a DAG structure; DAGs are considered more complex hierarchical structures than trees \cite{Silla2011}.  \textit{Number of paths:} an instance of GZ1 can be labeled with one of 6 distinct paths, one per leaf node. On the other hand, GZ2 contains 1265 different paths, approximately 210 times more than GZ1.

Now, why does MDWA produce higher scores than WHA in GZ1?  
The short answer is \textit{because MDWA accounts for \textbf{agreement} in internal classes/nodes}. WHA focuses solely on leaf nodes and cannot capture agreement in internal nodes. For example, suppose all annotators selected either CW or ACW: $P(CW) = P(ACW) = 0.5$, and $P(Elliptical) = P(Edge) = P(Merger) = P(DK) = 0.0$. WHA would assign a score of 0.4, overlooking the perfect agreement in the internal classes $Galaxy$ and $Spiral$. In contrast, MDWA incorporates agreement in internal nodes, resulting in a higher score\footnote{In tree structures, each dimension can also be identified by the parent nodes. In GZ1, there are three dimensions. Thus, $w_{Object} = w_{Galaxy} = w_{Spiral} = 1$, $\mathcal{CA}_{Object} = \mathcal{CA}_{Galaxy} = 1$, and $\mathcal{CA}_{Spiral} = 0.25$.} of 0.75.

Conversely, why does MDWA produce lower scores than WHA in GZ2?  
The short answer is \textit{because MDWA captures \textbf{disagreement} in internal classes/nodes}. Unlike tree hierarchies, where each leaf node is reached by a unique path, DAG hierarchies may allow multiple paths to the same leaf. Even if all annotators agree on the leaf node, they may have followed different paths. WHA cannot detect this disagreement, whereas MDWA penalizes it, see  footnote 6. %Examples illustrating this behavior are provided in Section~\ref{s:examples}.

\section{Conclusions and Future Work} \label{s:CFW}
In this work, MDWA was proposed to assess the agreement in hierarchical structures, both of tree and DAG type. Additionally, it was compared against WHA, an agreement function that determines the agreement at the leaf nodes of the hierarchy.
We conclude that MDWA must be used to score the agreement in any hierarchical structure. In tree-type hierarchies, MDWA takes agreement in internal nodes into account, whereas WHA does not, which can lead to underestimating the score of some instances. Moreover, in hierarchies of DAG type, MDWA is able to capture disagreement in internal nodes, while WHA does not. Therefore WHA should be avoided specially for DAG hierarchies.

%Scoring instances by agreement helps to choose those instances with high agreement to train confident models, as well as, discard instances with low agreement which can add noise to model and reduce its performance.

Future work will focus on training deep learning models for morphological galaxy classification for GZ2 and other surveys, using MDWA to select the {\em high} agreement instances.
%The future work consist on training models, by either selecting the instances with the highest agreement scores or removing the instances with the lowest scores, in both classification tasks, GZ1 and GZ2. 
%As it was mentionen, MDWA can be also applied to classical multi-dimensional task

\begin{credits}
\subsubsection{\scriptsize \ackname} 
\scriptsize 
The authors acknowledge the contribution of Teide High-Performance Computing facilities to the results of this research. TeideHPC facilities are provided by the Instituto Tecnológico y de Energías Renovables (ITER, SA). URL: \href{http://teidehpc.iter.es}{http://teidehpc.iter.es}. C.d.B. acknowledges support from the Spanish Ministerio de Ciencia, Innovación y Universidades (MICIU) and the European Regional Development Fund (ERDF) under reference PID2023-153342NBI00/10.13039/501100\-011033, from the Beatriz Galindo Senior Fellowship BG22/00166 funded by the MICIU, and the support from the Universidad de La Laguna (ULL) and the Consejería de Economía, Conocimiento y Empleo of the Gobierno de Canarias.

\end{credits}

\bibliographystyle{splncs04}
\bibliography{myBiblio}
%

%\newpage
%\appendix

\end{document}